\IfFileExists{ieeeconf.cls}
  {\documentclass[letterpaper, 10 pt, conference]{ieeeconf}}
  {\documentclass[letterpaper, 10pt, conference]{IEEEtran}}
\IEEEoverridecommandlockouts
\providecommand{\overrideIEEEmargins}{}
\usepackage[subtle]{savetrees}
\makeatletter 
\let\st@IEEEauthorhalign\@IEEEauthorhalign
\def\@IEEEauthorhalign{\microtypesetup{tracking=false}\st@IEEEauthorhalign}
\makeatother
\usepackage{iftex}
\ifXeTeX 
  \usepackage[T1]{fontenc}
\fi
\usepackage{amsmath,amssymb}
\usepackage{graphicx}
\usepackage{algorithm}
\usepackage[noend]{algpseudocode}
\usepackage{tikz}
\usetikzlibrary{arrows.meta,positioning,fit,backgrounds}
\usepackage{booktabs}
\usepackage{array}
\usepackage{multirow}
\usepackage{xcolor}
\usepackage{cite}
\usepackage[hidelinks]{hyperref}

\definecolor{RED}{rgb}{1,0,0}\definecolor{ORANGE}{rgb}{1,0.5,0}
\newcommand{\todo}[1]{\textcolor{red}{[TODO: #1]}}

\newcommand{\VLM}{\mathrm{VLM}}
\usepackage{xspace}
\usepackage{cuted}   
\usepackage{capt-of}
\newcommand{\method}{AutoStageRL\xspace} 
\newcommand{\Kset}{\mathcal{K}}
\newcommand{\Vset}{\mathcal{V}}
\newcommand{\Keng}{\mathcal{K}_{\mathrm{eng}}}

\title{\method: From Human Video to Long-Horizon\\ Loco-Manipulation Across Embodiments}

\author{Andrew Ting Yan Li, Zhelin Yang, Quentin Rouxel, and Fei Chen%
\thanks{All authors are with the Department of Mechanical and Automation Engineering, The Chinese University of Hong Kong, Hong Kong (e-mail: ali@mae.cuhk.edu.hk; zlyang@mae.cuhk.edu.hk; quentinrouxel@cuhk.edu.hk; f.chen@ieee.org).}%
\thanks{This work has been submitted to the IEEE for possible publication. Copyright may be transferred without notice, after which this version may no longer be accessible.}\\\mbox{}}

\begin{document}
\bstctlcite{IEEEexample:BSTcontrol}
\maketitle
\thispagestyle{empty}
\pagestyle{empty}

\begin{strip}
\vspace*{-46pt}
\centering
\IfFileExists{figures/figure1_preview.pdf}
  {\includegraphics[width=\textwidth]{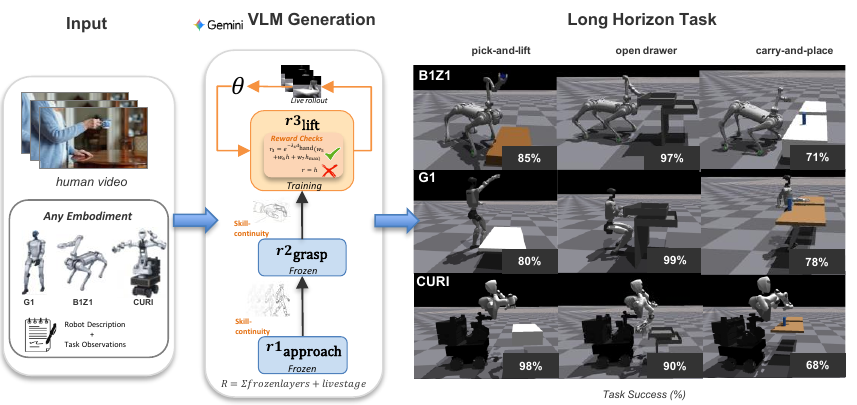}}
  {\IfFileExists{figures/fig1_hires.png}
    {\includegraphics[width=\textwidth]{figures/fig1_hires.png}}
  {\IfFileExists{figures/fig1_preview.png}
    {\includegraphics[width=\textwidth]{figures/fig1_preview.png}}
    {\fbox{\parbox[c][5.2cm][c]{0.97\textwidth}{\centering \todo{figures/fig1\_teaser.pdf}}}}}}
\captionof{figure}{\method\ turns one human video and a robot description into a trained RL policy. The VLM reads the task's stages from the video and writes a reward for each. Checks reject those that cannot train, completed stages stay active, and the skill-continuity constraint keeps acquired skills observable to later stages. Right: the trained policies at inference on B1Z1, G1, and CURI (rows) for the three tasks (columns), with success over 3 full pipeline runs.}
\label{fig:teaser}
\end{strip}

\begin{abstract}
Training a reinforcement learning (RL) policy for loco-manipulation requires an expert to shape a reward, a slow process even for a single skill. Long-horizon tasks are even harder: the expert must either write a complicated reward or divide the task into sub-tasks, write a reward for each, and keep each new reward from undoing the skills learned before it, and must redo all of it for every new robot. We present \method, which turns one human video and a robot description into a trained policy for any type of embodiment. A vision-language model (VLM) decomposes a long-horizon task into stages (sub-tasks), reads the task's intent from the human video, and writes a reward for each stage, and one policy learns the stages in sequence on top of the robot's pretrained whole-body controller. Because 95\% of the VLM's first-attempt sub-task rewards give no learning signal, two mechanisms make the generated rewards usable: reward checks reject untrainable rewards before any training, and a skill-continuity constraint keeps skills acquired in earlier stages rewarded in later stages. We show it on three types of embodiment, a quadruped manipulator (B1Z1), a humanoid (G1), and a wheeled manipulator (CURI), with one human video per task shared by all three. \method reaches a 68.1--98.6\% success rate on pick-and-lift, drawer opening, and carry-and-place, whereas Eureka-style baselines and an expert-designed reward never complete a task. With \method, different embodiments can be taught a new task using only a human video, task observations, and a robot description.

Code, prompts, generated rewards, and videos:\\
{\def\UrlBreaks{\do\/}\url{https://github.com/papers0314/AutoStageRL}}
\end{abstract}

\ifdefined\IEEEkeywords\else
  \newenvironment{IEEEkeywords}{\noindent\textit{Index Terms}---}{\par}
\fi

\section{Introduction}
\label{sec:intro}

The ambition of robot learning is a general-purpose robot that can solve various tasks. Locomotion~\cite{rudin2022walk} and single-step manipulation~\cite{chi2023diffusion} are now mature. Long-horizon tasks, however, such as walking to a table, grasping an object, and carrying it to another table, remain very difficult~\cite{gu2023multiskill}: the robot must chain skills that each depend on the one before.

To solve long-horizon tasks, two data-driven approaches dominate: imitation learning (IL) and reinforcement learning (RL). IL needs large amounts of demonstration data, whether teleoperated robot data~\cite{fu2024mobilealoha}, human data from handheld grippers~\cite{chi2024umi}, or egocentric human video~\cite{kareer2025egomimic}. RL has several unique advantages. It learns from its own practice in simulation and needs no demonstration data; in our case the only data is one human video. The same training applies to any robot that can be simulated. And because it explores safely in simulation, it can meet many failures and disturbances during training and learn to recover from them, which makes the policy robust~\cite{rudin2022walk}.

Deploying an RL pipeline, however, faces two bottlenecks. The first, and the focus of this paper, is training a task-level policy for each embodiment without an expert. For a long-horizon task, an engineer divides the task into stages (sub-tasks), writes shaping terms for each, retunes their weights over many training runs, and repeats this for every task and robot~\cite{ma2024eureka,liu2024vbc,fu2022deepwbc}. The second is deployment on the real robot. Sim-to-real transfer has mostly matured for locomotion but is still challenging for manipulation tasks; even so, RL policies trained only in simulation already pick up objects with a real legged manipulator~\cite{liu2024vbc,fu2022deepwbc} and open doors on a real quadruped with an arm~\cite{zhang2024door} and a real humanoid~\cite{weng2025hdmi}. We therefore address the first bottleneck, which can be studied entirely in simulation, and discuss deployment in Sec.~\ref{sec:conclusion}.

Large language models (LLMs) can write reward code~\cite{ma2024eureka,xie2024text2reward,yu2023language}, including from a demonstration video~\cite{zeng2024video2reward,stamatopoulou2025sds}. These systems, however, target single-phase skills such as gaits, or leave the task structure, that is, its stages and how their rewards combine, to a human~\cite{venuto2024car,wang2024robogen}. For long-horizon tasks, this structure is a large part of the difficulty. A human video is a natural way to supply it: a person performs the task once, and the video shows its stages and goals without prescribing how any particular body should move. Methods that imitate video track the demonstrator's motion, so they move human skills only to humanoids~\cite{allshire2025videomimic,weng2025hdmi}. Reading the task's intent instead lets one human video teach a quadruped and a wheeled robot, whose bodies share nothing with the human's, as well as a humanoid. To our knowledge, no prior system both derives a long-horizon task's stages from a human video and keeps the generated stage rewards active within one policy across embodiments (Sec.~\ref{sec:related}).

Generating the structure as well exposes two failure modes. First, a reward can look plausible yet give no learning signal: it pays the robot for standing still, or it barely changes as the robot starts moving toward the stage's goal, so training never starts. Of 100 rewards that our VLM wrote on its first attempt, 95 had such a defect. Second, and unlike the first not seen for a single skill, a skill learned in one stage can vanish in the next. Each stage's reward may read only the variables of its own goal. A lift reward, for example, reads heights, so it cannot reward the policy for keeping its grasp, and the policy loses grasps it had already learned. Which earlier skills a stage must keep is part of the task structure that a human would otherwise supply; \method adds them automatically (Sec.~\ref{sec:continuity}). Here we show that these two defects, rather than what each stage rewards, decide whether generated stage rewards train, and that both can be removed automatically.

We present \method (Fig.~\ref{fig:teaser}). A person specifies what the task is, through one human video, and what the robot is, through a short robot--task description of what a reward can observe and what the robot can physically do. A vision-language model (VLM) reads the stages and their goals from the video and writes a reward program for each. One policy network learns the stages in sequence on top of each robot's pretrained whole-body controller, which provides balance, locomotion, and a few scripted primitives (Sec.~\ref{sec:embodiments}).

Two mechanisms address the failure modes above. \emph{Reward checks} evaluate each candidate reward on a few synthetic states before training, reject those that give no learning signal, and return the reason to the VLM. A \emph{skill-continuity constraint} adds an engaged skill, such as the grasp, and the gripper command to the variables of the stage that inherits it, while the rewards of finished stages remain active, so the policy is still rewarded for earlier skills. The VLM also retunes the selected reward's weights from rollout video, following MotionVL~\cite{luo2026motionvl}.

This split lets one video serve all three robots. The video shows only the task; everything robot-specific is in the robot description: how far the arm reaches, where the base stops, and how the gripper holds an object. From the same video, the VLM plans the same stages for all three robots; only the numeric goals change. For example, the approach stage ends 0.34--0.48\,m from the object on G1 but 0.90--1.05\,m on CURI, whose arm reaches farther (Sec.~\ref{sec:analysis}).

We evaluate on a quadruped with an arm (Unitree B1 with a Z1 arm, B1Z1), a humanoid (Unitree G1), and a wheeled manipulator with a Franka arm (CURI), each on three long-horizon tasks (pick-and-lift, drawer opening, and carry-and-place), with one human video per task shared by all three robots. Our contributions are:
\begin{enumerate}
    \item \method, a pipeline that transfers long-horizon task skills from a single human video to different embodiments, with no hand-written reward (Sec.~\ref{sec:method});
    \item \emph{reward checks}, a mechanism that filters the VLM-generated rewards before any training, so that RL training needs no human reward tuning (Sec.~\ref{sec:gates});
    \item \emph{skill-continuity constraint}, a mechanism that keeps acquired skills rewarded in later training stages (Sec.~\ref{sec:continuity}).
\end{enumerate}
On all nine robot--task pairs, \method reaches a 68.1--98.6\% success rate, whereas Eureka-style baselines and VBC's hand-designed reward never complete a task (Sec.~\ref{sec:results}).

\begin{figure*}[t]
\centering
\IfFileExists{figures/figure2_preview.pdf}
  {\includegraphics[width=\textwidth,height=7.4cm,keepaspectratio]{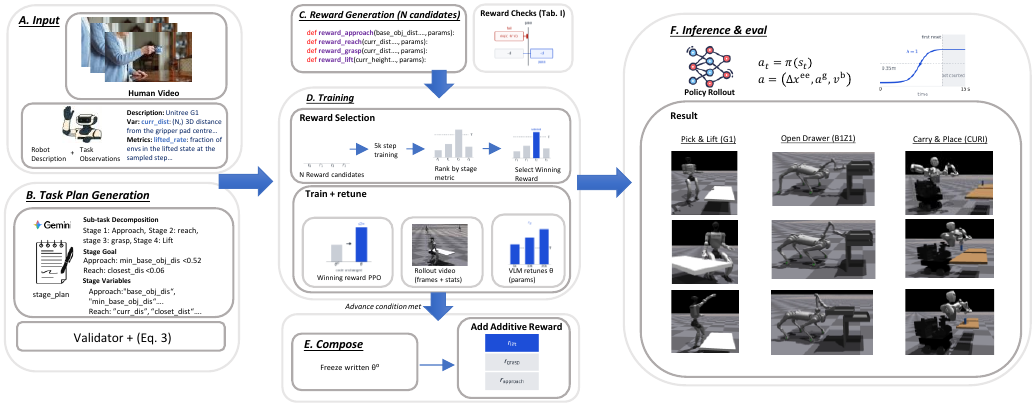}}
  {\IfFileExists{figures/fig2_preview.png}
    {\includegraphics[width=\textwidth,height=7.4cm,keepaspectratio]{figures/fig2_preview.png}}
    {\fbox{\parbox[c][4cm][c]{0.95\textwidth}{\centering \todo{figures/figure2\_preview.pdf}}}}}
\caption{\method. Once per task, the VLM plans the stages from the video and the robot description; plans that break a structural check or the skill-continuity constraint are returned to it. For each stage, the VLM writes candidate rewards, reward checks reject those that cannot train, a short training run selects one, and the VLM retunes its weights from rollout video. When the stage's goal is met, its reward is frozen at its written weights and kept for all later stages.}
\label{fig:pipeline}
\end{figure*}

\section{Related Work}
\label{sec:related}

\textbf{Language models as reward designers.}
Eureka~\cite{ma2024eureka} writes reward code from the environment source, selects candidates by training them, and refines the code from textual training statistics; DrEureka~\cite{ma2024dreureka} extends it to sim-to-real transfer, and Text2Reward~\cite{xie2024text2reward} and Language to Rewards~\cite{yu2023language} generate shaped rewards from instructions. MotionVL~\cite{luo2026motionvl} rescales the weights of existing reward terms from VLM critique of rendered rollouts, and RDA~\cite{lee2026rda} revises reward code from rollout video. Unlike these methods, which treat each reward independently on single-phase skills, we write every term from scratch, check its shape before training, and keep earlier skills rewarded in one policy.

\textbf{Language models as curriculum designers.}
RoboGen~\cite{wang2024robogen} decomposes generated tasks into sub-tasks with a reward each, trained separately on fixed-base arms; CurricuLLM~\cite{ryu2025curricullm} generates sub-task sequences for humanoid locomotion; and VLM-CaR~\cite{venuto2024car} verifies per-sub-task completion checks on trajectories. In mobile manipulation, stages and their rewards are still designed by hand, as in VBC's multi-stage teacher reward~\cite{liu2024vbc} and the separately rewarded skills of Deep Whole-Body Control~\cite{fu2022deepwbc}. Unlike these, \method derives the decomposition from a human video, generates every stage reward, and composes them into a single policy whose earlier skills must survive later stages.

\textbf{Reward machines and formal task specifications.}
Reward machines~\cite{icarte2018rm} and temporal-logic specifications~\cite{camacho2019ltl} expose a task's stage structure to the learner as an automaton whose transitions switch the active reward; ARM-FM~\cite{castanyer2025armfm} generates such machines with foundation models. Our stage plan acts as a linear reward machine; unlike reward machines, every stage reward is VLM-written code checked before training, and earlier stage rewards stay active, frozen, instead of being switched off.

\textbf{Rewards from video.}
Video2Reward~\cite{zeng2024video2reward} and SDS~\cite{stamatopoulou2025sds} write reward code from videos of periodic legged locomotion. Others score behavior directly with a pretrained VLM, through embedding similarity~\cite{rocamonde2024vlmrm,luo2026mvr} or preferences~\cite{wang2024rlvlmf,ghosh2025prefvlm,venkataraman2024offlinevlmf}; such rewards are queried online, not programs that can be checked and frozen. Unlike them, we read only the task's intent, its stages and goals, and write a reward program per stage that is checked and then frozen.

\textbf{Imitation from video and whole-body control.}
Motion-tracking methods learn locomotion from animal videos~\cite{zhao2025animal,yao2022vian} and humanoid skills from human videos~\cite{mao2025uh1,allshire2025videomimic,weng2025hdmi}, which requires a morphology close to the demonstrator's. Unlike them, we read \emph{what} the task is, not \emph{how} the demonstrator moves. Like prior loco-manipulation systems~\cite{fu2022deepwbc,liu2024vbc,ben2025homie}, we keep a pretrained whole-body controller fixed and learn only the high-level policy.

\section{Method}
\label{sec:method}

\subsection{Problem Formulation}
\label{sec:overview}

Given a video $D$ of a task and a robot description $\mathcal{M}$, \method produces a policy $\pi(a \mid s)$ that performs the task on that robot. The policy does not control the joints directly. The robot runs a pretrained whole-body controller, and $\pi$ sends it commands $a = (\Delta x^{\mathrm{ee}}, a^{\mathrm{g}}, v^{\mathrm{b}})$: a displacement of the end-effector pose, a gripper command, and forward and turn velocity commands for the base. All embodiments share this command layout, with one arm and one gripper, so the formulation does not cover bimanual manipulation. On G1, the policy commands the right arm; the left arm stays at its default pose. The task is divided into a plan $\mathcal{P} = (\sigma_1, \dots, \sigma_K)$ of $K \le K_{\max}$ stages, each with its own goal and its own reward,
\begin{equation}
\sigma_k = (\mathrm{desc}_k,\ c_k,\ V_k,\ \mathrm{mask}_k), \qquad V_k \subseteq \Vset .
\label{eq:stage}
\end{equation}
Here $\mathrm{desc}_k$ describes the skill in natural language, and $V_k$ lists the \emph{progress variables}, the only state variables that the reward of stage $k$ may read. The mask $\mathrm{mask}_k$ disables a subset of the action dimensions during the stage, for instance the end-effector commands while only the base should move. The advance condition $c_k = (m_k, \bowtie_k, \tau_k, n_k)$ names a logged metric $m_k \in \Kset$, a comparison ${\bowtie_k} \in \{<, >\}$, a threshold $\tau_k$, and a number of consecutive readings $n_k \ge n_{\min}$. Stage $k$ is complete when the last $n_k$ logged readings of $m_k$ all satisfy the threshold, so that a single noisy reading cannot end a stage.
One policy network is trained across all stages: stage $k$ starts from the final checkpoint of stage $k{-}1$, and every episode starts at the task's initial state, so the policy performs stages $1, \dots, k{-}1$ itself before it practices the new one.

\subsection{Framework}
\label{sec:framework}

Consider a person filmed walking to a table, grasping a cup, and lifting it. The VLM turns this video into a plan of three stages, approach, grasp, and lift, each with a measurable goal, and the same policy network learns them one after another, keeping each stage's reward once its goal is met (Fig.~\ref{fig:pipeline}, Algorithm~\ref{alg:pipeline}).

\label{sec:manifest}
\label{sec:behaviors}
\textbf{Robot description.} The VLM cannot see the robot. The robot--task description $\mathcal{M}$ (robot description for short) tells it what a reward can observe and what the robot can physically achieve:
\begin{itemize}
    \item a natural-language description of the robot and its controller;
    \item the set $\Vset$ of state variables a reward may read;
    \item the set $\Kset$ of metrics logged during training, with the subset $\Keng \subset \Kset$ that certifies engagement, such as the grasp rate;
    \item the layout of the action space;
    \item the behaviors $\mathcal{B}$ that the controller or simulation provides rather than the policy learns, such as balance, locomotion, and a workspace safety check that stops the base near the object (Table~\ref{tab:embodiments});
    \item the robot's physical limits and the episode start state.
\end{itemize}
The physical limits are measured once per robot by running scripted motions in simulation, for example the closest distance from the object at which the controller stops the base, and the offset between hand and object at which the gripper holds the object. They serve two purposes: plan thresholds are clipped to them, so that no stage asks for a state the robot cannot reach (Sec.~\ref{sec:plan}), and the reward checks build their test states from them (Sec.~\ref{sec:gates}). The description has a robot part and a task part, the \emph{task observations}. The robot part (the controller, the action layout, and the physical limits) is written once per robot and reused for every task. The task observations list the object's state variables and metrics, such as the drawer opening or the grasp rate, and are written once per task. The episode start state is taken from the simulation at the first step of an episode.

\textbf{What a human provides.} For a new task, a human records one video and writes the task observations; for a new robot, a human connects its controller and writes the robot part. The prompts, the reward checks, and the skill-continuity constraint are shared, unchanged, by all nine robot--task pairs.

\label{sec:plan}
\textbf{Stage plan.} The VLM receives 10 frames sampled uniformly from $D$, together with $\Vset$ and $\Kset$, and returns the plan $\mathcal{P}$. Each threshold $\tau_k$ is clipped to the physical limits in $\mathcal{M}$. A plan that violates a structural check (e.g., an unknown metric, an empty $V_k$, or $n_k < n_{\min}$) or the skill-continuity constraint (Eq.~\eqref{eq:continuity}) is returned to the VLM with the violation stated.

\textbf{When a stage ends.} Each stage trains for at most a full budget of $T_f$ steps. A stage other than the last can end earlier: training stops as soon as its advance condition $c_k$ holds, and the next stage begins. This early stop is allowed only after $0.25\,T_f$ steps, because a metric can briefly cross its threshold by chance before the skill is learned. In practice, most stages stop early. The final stage has no successor; it ignores $c_k$ and trains until its metric stops improving, with up to $E$ budget extensions while it is still improving.

\textbf{What the VLM writes.} For each stage, the VLM writes $N$ candidate rewards $r_k^{(i)}(s, a; \theta_k)$ as code. Every numeric coefficient is lifted into a parameter vector $\theta_k$ by parsing the reward's syntax tree, so the values the VLM wrote become $\theta_k^0$; coefficients inside an exponential are temperatures $\theta_{k,\lambda}$, and all others are weights $\theta_{k,w}$. The prompt states the goal of the stage, exposes only $V_k$, and states that the rewards of earlier stages are already present (Sec.~\ref{sec:compose}), so the VLM writes only the reward of the new stage.

\label{sec:select}
\textbf{Candidate selection.} The reward checks test a reward's shape, not how well it trains, so each candidate that passes them then trains for a short budget of $T_s$ steps on the composed reward (Eq.~\eqref{eq:compose}). Candidates are ranked by how close the mean of their stage metric $m_k$ over the last 25\% of training comes to the threshold $\tau_k$, capped at the threshold; among candidates that reach it, a small tie-break ($\beta$, Table~\ref{tab:hparams}) favors the one that reached it first. Some metrics, such as lift rate, cannot register progress within $T_s$ steps; if no candidate moves $m_k$, candidates are ranked by the change in their progress variables $V_k$ instead.

\label{sec:retune}
\textbf{Retuning from rollout video.} Retuning targets a failure that the checks cannot see: a reward with the right shape can still be mis-scaled (Sec.~\ref{sec:ablations}). The selected reward trains for the rest of its stage and pauses $P_r$ times, including once before training begins. At each pause, the VLM receives rendered rollout frames, behavior statistics, and its own history of parameter choices for the stage, which discourages oscillation, and proposes new weights. Each weight stays within $0.5\times$ to $50\times$ its written value and changes by at most $2\times$ per retune, so it keeps its sign (Table~\ref{tab:hparams}). Only weights are retuned. The threshold $\tau_k$ stays fixed because changing it would move the goal. The temperatures stay at their written values, capped at $\lambda_{\max}$, because sharpening them removes the gradient at realistic grip distances ($e^{-10 \cdot 0.06} = 0.55$ at a 6\,cm offset, but $e^{-100 \cdot 0.06} = 0.0025$). Retuning never changes the reward code, so the structure that the VLM wrote and the checks verified is preserved.

\subsection{Reward Checks}
\label{sec:gates}

Reward checks reject rewards that cannot train, before any training is spent on them. They test the shape of a reward, and the VLM still chooses every term and weight. Each candidate is evaluated on a few synthetic test states that need neither training nor human input. A stage's start state is the episode start state with the goals of all earlier stages already met, for example the hand at the grasp distance when the lift stage begins. Its goal state sets the stage's variable to the threshold $\tau_k$, and the states in between interpolate linearly between the two. Each check asks one question (Table~\ref{tab:gates}), such as whether the robot earns reward for doing nothing, or whether the reward rises as soon as the robot starts to make progress. For example, a reward built only from terms like $e^{-5d}$ barely changes when the robot is 1.7\,m away, so the policy gets almost no signal at the start. Which checks apply depends on the type of stage: progress, grasp, or release. A reward that fails goes back to the VLM with the reason, up to $N_{\mathrm{ret}}$ times.

\begin{table}[t]
\centering
\caption{Main reward checks (P: progress, G: grasp, R: release stage). Lift, carry, and place stages add variants; hold over hover and upright grasp apply to objects prone to tipping. The released code lists all checks and their margins.}
\label{tab:gates}
\footnotesize
\setlength{\tabcolsep}{3pt}
\begin{tabular}{@{}lcl@{}}
\toprule
Check & Stage & Pass condition \\
\midrule
Variable purity & all & reads only the stage's variables $V_k$ \\
No idle reward & all & standing still earns almost nothing \\
Initial gradient & P, G & rises within the first 5\% of progress \\
Goal separation & P & the goal earns more than the start \\
Attempt dominance & P & trying and failing beats not trying \\
Stopping distance & P & stopping short of the goal earns less \\
Grasp locality & G & closing the gripper is rewarded only near the object \\
Hold over hover & G & holding the object beats hovering above it \\
Upright grasp & G & holding it tipped earns less than upright \\
Release at goal & R & opening at the goal beats holding on \\
\bottomrule
\end{tabular}
\end{table}

\subsection{Skill-Continuity Constraint}
\label{sec:continuity}

\label{sec:compose}
\textbf{Additive composition.} When stage $k$ finishes, its reward is frozen and kept. The reward used while training stage $k$ is
\begin{equation}
R_k(s,a) = \sum_{j<k} r_j\big(s,a;\,\theta_j^{0}\big) + r_k\big(s,a;\,\theta_k\big),
\label{eq:compose}
\end{equation}
where $\theta_k$ are the stage reward's numeric parameters and $\theta_k^0$ the values the VLM wrote (Sec.~\ref{sec:framework}). While it learns stage $k$, the policy is therefore still rewarded for completing stages $1, \dots, k{-}1$ in every episode; a stage trained on its own reward alone can undo them (Sec.~\ref{sec:results}). Frozen rewards use the parameters that the VLM wrote, not their retuned values (\emph{written-weight freezing}). Retuning (Sec.~\ref{sec:retune}) often inflates a few weights to push one skill over its threshold; freezing the written weights keeps that escalation inside its stage, so each frozen reward is the one that passed the checks.

\textbf{The constraint.} Additive rewards keep a skill rewarded only if a later reward can still observe it. Progress metrics, such as distances and heights, stay observable in later stages; an engagement metric, which certifies contact or a grasp, does not (Sec.~\ref{sec:intro}). Let $\phi(m)$ denote the state variable that metric $m$ reads. The \emph{skill-continuity constraint} requires
\begin{equation}
m_k \in \Keng \;\Longrightarrow\; \{\phi(m_k),\, a^{\mathrm{g}}\} \subseteq V_{k+1},
\label{eq:continuity}
\end{equation}
so that the stage after an engagement stage can both observe the engagement and command the gripper. The reward prompt for that stage also asks for a tunable term that maintains the inherited skill, without prescribing its form or weight.

\begin{algorithm}[t]
\caption{\method: from one video to a trained policy}
\label{alg:pipeline}
\begin{algorithmic}[1]
\Require video $D$, robot description $\mathcal{M}$
\Ensure stage plan $\mathcal{P}$, stage rewards $r^\ast_{1:K}$, policy $\pi$
\State $\mathcal{P} \gets \VLM_{\mathrm{plan}}(D, \mathcal{M})$
\While{$\mathcal{P}$ violates structural checks or Eq.~\eqref{eq:continuity}}
    \State $\mathcal{P} \gets \VLM_{\mathrm{plan}}(D, \mathcal{M}, \text{violations})$
\EndWhile
\State $R_{\mathrm{frozen}} \gets 0$
\For{$k = 1, \dots, K$}
    \State $C \gets \emptyset$
    \For{$i = 1, \dots, N$} \Comment{generate and check}
        \State $r \gets \VLM_{\mathrm{write}}(\sigma_k, V_k)$
        \For{up to $N_{\mathrm{ret}}$ retries while $r$ fails a check}
            \State $r \gets \VLM_{\mathrm{write}}(\sigma_k, V_k, \text{diagnostics})$
        \EndFor
        \If{$r$ passes all checks} $C \gets C \cup \{r\}$ \EndIf
    \EndFor
    \For{$r \in C$} \Comment{select}
        \State train on $R_{\mathrm{frozen}} + r$ for $T_s$ steps; score $F_r$
    \EndFor
    \State $r^\ast \gets \arg\max_{r \in C} F_r$ \Comment{fallback: movement in $V_k$}
    \State $\theta \gets \theta^0(r^\ast)$
    \Repeat \Comment{train with retunes}
        \State $\theta \gets \VLM_{\mathrm{refine}}(O, H, \theta^{0:p})$ within bounds
        \State train $\pi$ on $R_{\mathrm{frozen}} + r^\ast(\cdot;\theta)$
    \Until{$c_k$ holds ($k<K$) or plateau ($k=K$)}
    \State $R_{\mathrm{frozen}} \gets R_{\mathrm{frozen}} + r^\ast(\cdot;\theta^0)$ \Comment{written weights}
\EndFor
\State \Return $\mathcal{P}$, $r^\ast_{1:K}$, $\pi$
\end{algorithmic}
\vspace{2pt}
\parbox{\columnwidth}{\footnotesize \textit{Notation.} $\mathcal{P} = (\sigma_1, \dots, \sigma_K)$: stage plan, with advance condition $c_k$ and progress variables $V_k$ (Eq.~\eqref{eq:stage}). $C$: candidates that pass the checks; $N$: candidates per stage; $N_{\mathrm{ret}}$: retries. $F_r$: selection score (Sec.~\ref{sec:select}). $\theta^0$: written parameters; $\theta^{0:p}$: those chosen up to pause $p$. $O$, $H$: rollout frames, behavior statistics. $R_{\mathrm{frozen}}$: frozen earlier-stage rewards (Eq.~\eqref{eq:compose}). The same network $\pi$ is trained in every stage.}
\end{algorithm}
\section{Experiments}
\label{sec:setup}

\subsection{Embodiments}
\label{sec:embodiments}

The three robots differ in base, arm, and controller but share one command layout: an end-effector displacement, a gripper command, and forward and turn velocity commands for the base (Sec.~\ref{sec:overview}). Table~\ref{tab:embodiments} lists their behaviors $\mathcal{B}$.

\begin{table}[t]
\centering
\caption{Embodiments and the behaviors their controller or environment provides ($\mathcal{B}$, Sec.~\ref{sec:behaviors}). IK: inverse kinematics.}
\label{tab:embodiments}
\footnotesize
\setlength{\tabcolsep}{3pt}
\begin{tabular}{@{}l >{\raggedright\arraybackslash}p{1.75cm} >{\raggedright\arraybackslash}p{1.45cm} >{\raggedright\arraybackslash}p{2.75cm}@{}}
\toprule
Robot & Base, arm & Controller & Provided behaviors $\mathcal{B}$ \\
\midrule
B1Z1 & quadruped; Z1 6-DoF, 1-DoF gripper & VBC~\cite{liu2024vbc} & base stops near the object \\
\addlinespace
G1 & humanoid; 7-DoF arm, Dex1-1 gripper & HOMIE~\cite{ben2025homie} + IK & base stops near the object; automatic squat \\
\addlinespace
CURI & wheeled; Franka 7-DoF, parallel gripper & velocity servo + IK & base stops near the object \\
\bottomrule
\end{tabular}
\end{table}

On all three robots, the environment stops the base near the object as a workspace safety check and, in carry-and-place, walks the base to the goal table once the object has been held long enough. G1 also squats automatically, because HOMIE locks its waist and limits how low it can reach.

\subsection{Tasks}

Each task (Fig.~\ref{fig:teaser}) has one human demonstration video, recorded once and shared by all three robots. The robot starts 1.3--2\,m from the object. An evaluation episode lasts 15\,s and counts as a success only if the condition below is met before the environment's first reset.
\begin{itemize}
    \item \textbf{Pick-and-lift:} walk to a table, grasp a cube, and lift it more than 0.35\,m, with the cube still in the hand.
    \item \textbf{Open drawer:} walk to a cabinet, grasp the handle, and pull the drawer at least 0.10\,m open while holding the handle.
    \item \textbf{Carry-and-place:} grasp an upright bottle, carry it to a second table, and set it down upright with the gripper open and clear.
\end{itemize}

\subsection{Baselines, Ablations, and Robustness Tests}
\label{sec:ablation_setup}

\textbf{Baselines.} No prior VLM pipeline keeps generated stage rewards active within one policy (Sec.~\ref{sec:intro}), so we start from Eureka, which was shown on single-phase skills, and give it one more piece of our pipeline at a time. All baselines share the same VLM, demonstration, environment, provided behaviors $\mathcal{B}$, and 48-episode evaluation on B1Z1 pick-and-lift, so a difference in outcome comes from the pipeline's components, not from the VLM. \emph{Eureka}~\cite{ma2024eureka} writes whole-task rewards, four per round for three rounds, each trained 5k steps from scratch (60k steps), and the best is evaluated. \emph{Eureka + scaffold} adds a human three-stage scaffold (navigation with the arm locked, manipulation, and the full task including the lift) and resumes each round from the previous winner, but each round trains on its own reward only (150k steps, against 81.5k for \method). \emph{Eureka + reward checks} keeps only candidates that pass our reward checks; the winner trains until it plateaus. \emph{Human plan + additive} adds a human plan (approach, grasp, lift) and our additive composition, sample count, and per-stage budget, without reward checks, skill-continuity constraint, or retuning. A last baseline uses no VLM: \emph{VBC reward} trains VBC's hand-designed 15-term pick reward~\cite{liu2024vbc} unchanged, with the same controller, 4,096 parallel environments, and a comparable budget (74k steps); it tests VBC's reward at our budget and command interface, not VBC's full training pipeline.

\textbf{Ablations.} Each removes one component, mostly on B1Z1 pick-and-lift. Ablations, robustness tests, and figures use one of the three full runs per robot--task pair, the \emph{reference run}. \emph{No reward checks} reruns the whole pipeline on the reference run's plan without the checks. To test whether rejected rewards really train worse, six first-attempt rewards (from separate VLM calls) and four rewards that passed the checks also each train for $T_s$ steps on the approach and grasp stages. \emph{No skill-continuity constraint}: from the reference run's grasp checkpoint, only the lift stage trains, with and without the constraint (2 seeds each). \emph{No retuning}: a stage trains at its written weights $\theta^0$ instead of being retuned, on B1Z1's grasp stage (also with every weight scaled by 0.25) and on G1's place stage.

\textbf{Robustness tests.} We evaluate each task's reference policy, without retraining, in scenes it never saw during training, with the same 48-episode evaluation protocol. In all nine tasks, the robot starts 2.5\,m from the object instead of 1.3--2\,m. In pick-and-lift, we also move the cube 5\,cm deeper or 10\,cm sideways, scale it by 0.8 or 1.2, or raise or lower the table by 5\,cm. Each result is compared with the same policy in the standard scene.

\subsection{Evaluation and Implementation}

Each robot--task pair is run three times through the full pipeline, from the stage plan to the final policy. Each run's policy is evaluated over 48 episodes (16 parallel environments, each with evaluation seeds 1--3), and we report success as the mean and standard deviation over the three full pipeline runs. The VLM is Gemini~3.1~Pro~\cite{gemini}. Policies are trained with PPO~\cite{schulman2017ppo} and evaluated in Isaac Gym~\cite{makoviychuk2021isaac}. Training length is not set per task; it follows the VLM's stage conditions within the caps of Table~\ref{tab:hparams}. One set of hyperparameters (Table~\ref{tab:hparams}) serves all robots and tasks. The reference B1Z1 pick-and-lift run took 6.4\,h on two RTX~6000 Ada GPUs and 40 VLM calls.

\begin{table}[t]
\centering
\caption{Pipeline hyperparameters, shared by all robots and tasks.}
\label{tab:hparams}
\footnotesize
\setlength{\tabcolsep}{3pt}
\begin{tabular}{@{}ll@{}}
\toprule
Parameter & Value \\
\midrule
Demonstration frames; max.\ stages $K_{\max}$ & 10; 5 \\
Candidates $N$; check retries $N_{\mathrm{ret}}$ & 2; 6 \\
Selection / full budget per stage $T_s$ / $T_f$ & 3--5k / 20k steps \\
Retunes $P_r$; final-stage extensions $E$ & 3; 2 \\
Min.\ readings $n_{\min}$; temperature cap $\lambda_{\max}$; $\beta$ & 3; 10; 0.009 \\
Weight bounds; change per retune & $[0.5, 50]\times\theta^0_w$; $\le 2\times$ \\
\bottomrule
\end{tabular}
\end{table}

\section{Results}
\label{sec:results}

\begin{table}[t]
\centering
\caption{Success (\%): mean $\pm$ std over 3 full pipeline runs per cell, each run's policy evaluated on 48 episodes.}
\label{tab:main}
\footnotesize
\setlength{\tabcolsep}{4pt}
\begin{tabular}{@{}lccc@{}}
\toprule
Robot & Pick-and-lift & Open drawer & Carry-and-place \\
\midrule
B1Z1 & 84.7 $\pm$ 8.7 & 96.5 $\pm$ 1.2 & 70.8 $\pm$ 4.2 \\
G1   & 79.9 $\pm$ 6.7 & 98.6 $\pm$ 1.2 & 77.8 $\pm$ 9.8 \\
CURI & 97.9 $\pm$ 3.6 & 90.3 $\pm$ 15.1 & 68.1 $\pm$ 4.3 \\
\bottomrule
\end{tabular}
\end{table}

\subsection{Main Results}

\begin{figure*}[t]
\centering
\IfFileExists{figures/fig4_curves.pdf}
  {\includegraphics[width=\textwidth]{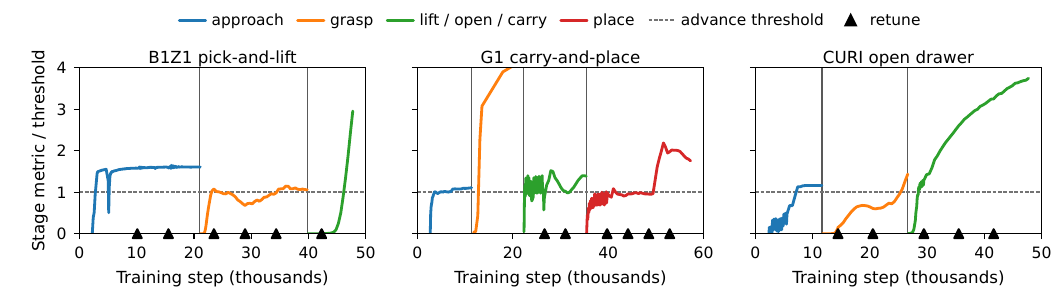}}
  {\fbox{\parbox[c][4cm][c]{0.95\textwidth}{\centering \todo{figures/fig4\_curves.pdf}}}}
\caption{Stage-by-stage training of one task per robot, from selection through full training. The y-axis is the current stage's metric divided by its advance threshold $\tau_k$, the value the metric must reach before the next stage starts (Sec.~\ref{sec:overview}), so the threshold is at 1 (dashed); for approach, it is the fraction of the way from the start distance to $\tau_k$. Vertical lines mark stage boundaries and triangles VLM retunes; curves are running means over five readings. B1Z1's base distance is recovered from its logged approach reward, a known function of it.}
\label{fig:curves}
\end{figure*}

Table~\ref{tab:main} reports success over 3 full pipeline runs for all nine robot--task pairs, with the same prompts and reward checks; only the robot description and the demonstration differ. Carry-and-place is the hardest task on every robot (68.1--77.8\%). Drawer opening is the easiest on B1Z1 and G1; on CURI, pick-and-lift is higher (97.9\%) than drawer opening (90.3\%). Fig.~\ref{fig:curves} follows one task per robot: each stage passes its threshold before the next starts. Each curve shows only the current stage's own metric, so it starts near zero while the earlier skills are still performed in every episode. B1Z1's lift stage stayed near zero for 5k steps, then rose to three times its threshold; G1's place stage held at its threshold for 10k steps and doubled it after retuning.

\textbf{Where the policies fail.} The reference policies, one per cell, reach the object in every episode and fail only after touching it. On pick-and-lift, most failures are missed grasps: B1Z1 grasps the cube in 94\% of episodes and G1 in 81\%. On carry-and-place, B1Z1 and CURI grasp the bottle in 98\% and 94\% of episodes, and the remaining failures split about evenly between tipping the bottle during the walk and missing the place. Drawer opening rarely fails, and the policies open the drawer further than the required 0.10\,m.

\textbf{Robustness.} Do the policies depend on the exact training scene? Mostly not. These values come from each pair's reference policy (Sec.~\ref{sec:ablation_setup}), not the three-run average of Table~\ref{tab:main}, so their standard-scene success can differ from it. Starting 2.5\,m away instead of 1.3--2\,m lowers pick-and-lift and carry-and-place by at most 2 points and often raises success: across robots, pick-and-lift reaches 72.9--95.8\% and carry-and-place 66.7--68.8\%. Drawer opening loses at most 10 points (85.4--97.9\%). In pick-and-lift, moving the cube or the table lowers success by at most 12.5 points. Cube size matters most: a 0.8$\times$ cube lowers success to 52.1\% on both legged robots and 83.3\% on CURI, and a 1.2$\times$ cube by up to 12.5 points.

\subsection{Comparison with Eureka and Ablations}
\label{sec:ablations}

\begin{table}[t]
\centering
\caption{Baselines and ablations (Sec.~\ref{sec:ablation_setup}): success and the number of episodes that complete each stage. \method (fixed plan) uses the ablations' stage plan.}
\label{tab:ablation}
\footnotesize
\setlength{\tabcolsep}{2.5pt}
\begin{tabular}{@{}lcc@{}}
\toprule
Variant & Success (\%) & \shortstack{Approach /\\[-1pt] grasp / lift} \\
\midrule
\method (fixed plan) & 91.7 $\pm$ 7.2 & 48 / 46 / 44 \\
No reward checks & 0.0 $\pm$ 0.0 & 45 / 0 / 0 \\
Lift only, with constraint$^\ast$ & 89.6 & 96 / 88 / 86 \\
Lift only, without constraint$^\ast$ & 69.8 & 96 / 73 / 67 \\
Human plan + additive & 0.0 $\pm$ 0.0 & 48 / 0 / 0 \\
\midrule
Eureka & 0.0 $\pm$ 0.0 & 37 / 0 / 0 \\
Eureka + scaffold & 0.0 $\pm$ 0.0 & 34 / 0 / 0 \\
Eureka + reward checks & 0.0 $\pm$ 0.0 & 48 / 0 / 0 \\
VBC reward & 0.0 $\pm$ 0.0 & 48 / 0 / 0 \\
\bottomrule
\end{tabular}\\[2pt]
\parbox{\columnwidth}{\footnotesize $^\ast$2 runs from the same grasp checkpoint; counts over 96 episodes.}
\end{table}

\textbf{Why do the baselines fail?} Every baseline reaches the table in most episodes (34 to 48 of 48; Table~\ref{tab:ablation}; Eureka variants, which have no stages, are scored with \method's stage conditions), but none grasps the cube. Plain Eureka grasps in at most 27.6\% of training episodes and never lifts the cube. With a human scaffold, each round trains only on its own reward, so the next round's reward drops the walking term and the robot walks back away from the table. The reward checks reject all 12 plain-Eureka rewards for rewarding standing still; the best whole-task reward that passes still leaves the hand 0.62\,m from the cube. With a human plan and additive composition but none of our other components, the hand ends the grasp stage 1.1\,m from the cube; on G1's drawer this baseline opens 2 of 48. VBC's hand-designed reward plateaus after about 20k of 74k steps, before its lift terms are ever earned.

\textbf{Do the reward checks matter?} Yes: without them, no grasp is learned. Rerun without the checks, the pipeline passes the approach stage but never grasps the cube (0.1\% training grasp rate). Rewards the checks reject also train worse: of six unchecked rewards per stage, 2 approach rewards reached the threshold and no grasp reward grasped, whereas all four checked approach rewards reached it and the best checked grasp reward reached 53\%; nine of ten drafts rejected by a shape check missed their threshold.

\textbf{How often are the checks needed?} Almost always. Only 5 of 100 first-attempt rewards (21 runs) passed as written, most often failing by rewarding idling (48\%) or giving no gradient where the stage begins (29\%). With the failed check fed back to the VLM, 30, 61, and 82 passed after one, two, and five retries, and 18 never passed within $N_{\mathrm{ret}}{=}6$. Passing is not enough on its own: three of the four checked grasp rewards still finished at 0\%, which is why survivors are compared by training (Sec.~\ref{sec:select}).

\textbf{Does skill continuity matter?} Yes: without it, the lift stage drops grasps the policy already had. Training only the lift stage from the same grasp checkpoint, the constraint lifts the cube in 87.5\% and 91.7\% of 48 episodes against 60.4\% and 79.2\% without it, and keeps the grasp in 88 of 96 episodes against 73.

\textbf{Does retuning matter?} Only when the written weights are badly scaled. At its written weights, B1Z1's grasp stage passes its 35\% threshold without retuning (42.1\%) and grasps in 77\% of 48 episodes, against 81\% with retuning. With every weight scaled by 0.25, retuning reached the threshold in one of two seeds (39.9\%, 33.8\%) and without it neither did (21.9\%, 11.7\%). On G1's place stage, two runs without retuning placed 25 and 24 of 48 at 47.5k steps, against 23 with retuning; by 57.5k one fell to 2 and the other reached 28.

\subsection{What the VLM Writes}
\label{sec:analysis}

\begin{table}[t]
\centering
\caption{Advance conditions in the nine VLM-written plans: threshold and, in parentheses, readings $n_k$. Approach: base--object distance (m); others: rates.}
\label{tab:plans}
\footnotesize
\setlength{\tabcolsep}{2.5pt}
\resizebox{\columnwidth}{!}{%
\begin{tabular}{@{}llcccc@{}}
\toprule
Task & Robot & Approach & Grasp rate & Lift / open / carry & Place \\
\midrule
\multirow{3}{*}{Lift}   & B1Z1 & ${<}0.65$ (5) & ${>}0.35$ (3) & ${>}0.10$ (3) & -- \\
                        & G1   & ${<}0.34$ (5) & ${>}0.20$ (5) & ${>}0.20$ (5) & -- \\
                        & CURI & ${<}1.05$ (3) & ${>}0.30$ (3) & ${>}0.20$ (5) & -- \\
\midrule
\multirow{3}{*}{Drawer} & B1Z1 & ${<}0.05^\ast$ (5) & ${>}0.30$ (5) & ${>}0.30$ (10) & -- \\
                        & G1   & ${<}0.48$ (5) & ${>}0.30$ (5) & ${>}0.30$ (5) & -- \\
                        & CURI & ${<}0.90$ (5) & ${>}0.20$ (5) & ${>}0.20$ (5) & -- \\
\midrule
\multirow{3}{*}{Carry}  & B1Z1 & ${<}0.70$ (5) & ${>}0.20$ (5) & ${>}0.25$ (5) & ${>}0.20$ (5) \\
                        & G1   & ${<}0.40$ (5) & ${>}0.20$ (5) & ${>}0.25$ (5) & ${>}0.20$ (5) \\
                        & CURI & ${<}0.95$ (5) & ${>}0.40$ (5) & ${>}0.25$ (5) & ${>}0.40$ (3) \\
\bottomrule
\end{tabular}}\\[3pt]
\parbox{\columnwidth}{\footnotesize $^\ast$Merged approach-and-reach stage, certified by the hand--handle distance.}
\end{table}

\textbf{Plans.} One video per task yields the same stage \emph{skeleton} on all three robots: every lift and drawer plan has approach, grasp, and lift or pull, and every carry plan adds carry and place (Table~\ref{tab:plans}); only B1Z1's drawer plan merges approach and reach. Only the \emph{thresholds} follow the embodiment: the approach distance grows with reach, from 0.34--0.48\,m (G1) through 0.65--0.70\,m (B1Z1) to 0.90--1.05\,m (CURI), mostly at the stopping distance in the robot description. The plan also does not depend on the input format: planning each B1Z1 task five times from the video and five times from a written description of the task gives the same skeleton in 29 of 30 plans, with matching thresholds. A written description works as well, but it is the human who divides the task into steps; from a video, the VLM finds the stages itself. Every plan has a grasp stage followed by one that relies on it, so the skill-continuity constraint was active in all nine runs.

\textbf{Rewards.} In the lift reward of the 91.7\% B1Z1 run, two of the four terms keep the inherited grasp through the variables that the skill-continuity constraint adds: they reward a closed gripper near the cube and penalize hand--cube distance.
\subsection{Discussion}
\label{sec:discussion}

Across the nine robot--task pairs, the hard part is grasping the object and keeping hold of it, not reaching it: the final policies and the baselines reach the object, yet no baseline grasps it. Once a grasp is learned, the risk shifts to keeping it: without the skill-continuity constraint, the lift stage loses learned grasps (Table~\ref{tab:ablation}).

This explains why existing reward generators do not carry over to long-horizon tasks. Eureka-style selection among whole-task rewards works for single-phase skills; here all 12 plain-Eureka rewards favored standing still, so selection could only choose among defective rewards. Switching a finished stage's reward off, as reward machines do~\cite{icarte2018rm,castanyer2025armfm}, risks what the scaffolded Eureka baseline shows: once a round no longer rewarded walking, the robot walked away from the table. Frozen stage rewards that stay active avoid this without hand-written terms that tie the stages together.

What a new task or robot requires therefore depends on how the robot must handle the object. A new task whose stages approach, grasp, move, and release objects needs only a new video and new task observations. A task with a new way of handling objects, such as tool use, also needs new reward checks; bimanual manipulation also needs a second arm in the command layout.

\section{Conclusion}
\label{sec:conclusion}

We presented \method, a framework that transfers a long-horizon skill from one human video to robots with and without a humanoid structure, with no hand-written reward. With one human video per task, it trained nine policies on a quadruped manipulator, a humanoid, and a wheeled manipulator at a 68.1--98.6\% success rate over 3 full pipeline runs, whereas Eureka-style baselines and a hand-designed reward never completed a task. Two mechanisms make such long-horizon tasks trainable: reward checks ensure that each generated stage reward gives a learning signal where its stage begins, and the skill-continuity constraint keeps earlier skills, such as a grasp, rewarded in later stages.

\textbf{Future work.} Our next step is deployment on the physical robots, whose controllers the policies already command~\cite{liu2024vbc,ben2025homie}. Following prior sim-to-real loco-manipulation, this requires distilling the final policy into one that reads the object's state from sensors, and randomizing contact dynamics during training~\cite{liu2024vbc,zhang2024door,weng2025hdmi}. We will also test the reward checks on unseen tasks, and relax the limits that each robot's pretrained controller places on what the policy can learn, such as G1's locked waist.

\bibliographystyle{IEEEtran}
\bibliography{refs}

\end{document}